\documentclass[journal]{IEEEtran}

\usepackage[T1]{fontenc}
\usepackage{amsmath, amssymb, bm}
\usepackage{booktabs}
\usepackage{graphicx}
\graphicspath{{./}}
\usepackage{matfig}
\usetikzlibrary{shapes.geometric}
\usepackage{cite}
\usepackage[hidelinks]{hyperref}

\newcommand{\vect}[1]{\bm{#1}}

\begin{document}

\title{Neural Networks for the Representation of Physical Systems: What Do They Learn?}

\author{Pascal~A.~Schirmer}

\markboth{AI-Learning, December 2026}{Schirmer: Neural Networks for the Representation of Physical Systems}

\maketitle

\begin{abstract}
Neural networks are increasingly used to represent physical systems directly from data, yet the choices that decide
whether a network can represent the physics at all, such as the input window, the type of memory, or the spatial
coupling, are rarely related to the system that is learned. This study uses the thermal behavior of power
semiconductor chips on a liquid-cooled copper heat spreader as a transparent test case, whose three-dimensional heat
conduction problem is reduced exactly to a plate, a line, and a single node. Multi-Layer Perceptrons (MLPs), temporal
and spatial Convolutional Neural Networks (CNNs), Long Short-Term Memory (LSTM) networks, convolutional LSTMs,
Transformers, and Fourier Neural Operators (FNOs) are interpreted as Finite and Infinite Impulse Response (FIR, IIR)
filters, learned stencils, and spectral filters, and are compared on a common mission profile. The error spans two
orders of magnitude for the same physics and is set by the structure of the model rather than by its size: a CNN with
609 weights predicts the temperature field 60 times more accurately than a dense network with 394\,368 weights. Trained
models recover the physics that their structure encodes remarkably well, e.g., the moments of the learned diffusion
kernel agree with the physical ones, and the LSTM cell state acts as a heat capacity. In contrast, the Joule law is not
learned independently of the activation function, and although every weight of a trained network carries information,
95\,\% of them can be removed when the network is retrained, whereas the physical system has two parameters. Learning
physics with neural networks is thus still far behind learning language, and networks should serve as reduced-order
models where the physics cannot be modeled, rather than replace models that can.
\end{abstract}


\section*{Nomenclature}
\begin{IEEEdescription}[\IEEEusemathlabelsep\IEEEsetlabelwidth{$\vect f_n, \vect i_n, \vect o_n$}]
\item[$\theta, \bar\theta$] Temperature rise above coolant, its area mean (K).
\item[$P, i, R$] Chip losses (W), current (A), electrical resistance ($\Omega$).
\item[$\dot q, q''$] Loss density (W/m$^3$), areal loss density (W/m$^2$).
\item[$k, \rho c, \kappa$] Conductivity, volumetric heat capacity, diffusivity.
\item[$d, h$] Spreader thickness (m), heat transfer coefficient.
\item[$R_\mathrm{th}, \tau_\mathrm c$] Thermal resistance (K/W), cooling time constant (s).
\item[$\Delta t, \Delta x$] Time step (s), cell size (m).
\item[$a$] Decay per time step, $e^{-\Delta t/\tau_\mathrm c}$ (--).
\item[$\mathrm{Bi}_d$] Biot number across the thickness (--).
\item[$\mathrm{Fo}, \beta$] Fourier number and cooling per step (--).
\item[$\vect\Phi, \vect\Psi$] Exact one-step operators of the field (--).
\item[$\vect L, \vect s_n$] Laplacian (--), heating per step and cell (K).
\item[$h_k, G_m$] Impulse response at lag $k$, transfer function of mode $m$.
\item[$W, R_\mathrm f$] MLP window, TCN receptive field (samples).
\item[$L, K, C, H$] Layers, kernel size, channels, hidden units (--).
\item[$\vect W_l, \vect b_l$] Weights and biases of layer $l$.
\item[$\vect c_n, \vect h_n$] Cell and hidden state of an LSTM.
\item[$\vect f_n, \vect i_n, \vect o_n$] Forget, input, and output gate.
\item[$\vect g_n$] Candidate content of an LSTM.
\item[$\alpha_{n,j}$] Attention weight of token $j$ for token $n$ (--).
\item[$y, e_\mathrm{0D}$] Normalized mean rise, its Root Mean Square Error (RMSE).
\end{IEEEdescription}

\section{Introduction}
\IEEEPARstart{D}{eep} learning has changed the processing of language and images within one decade
\cite{LeCun2015, Goodfellow2016}. Transformer-based language models learn grammar, facts, and simple reasoning from
raw text \cite{Vaswani2017, Devlin2019, Brown2020}, generalize to tasks they were never trained on, and are
increasingly used to assist research in mathematics and the natural sciences. It is therefore tempting to put the
same expectations into these networks for physical systems: instead of deriving and parametrizing a model, the map
from the inputs (e.g., the losses of a semiconductor) to the outputs (e.g., its temperature) is learned from
measurements. Feedforward and recurrent networks \cite{Hochreiter1997}, temporal and spatial convolutions
\cite{Waibel1989, Yu2016, LeCun1998, Long2018}, their combination \cite{Shi2015}, Physics-Informed Neural Networks
(PINNs) \cite{Raissi2019, Karniadakis2021}, Transformers, and neural operators \cite{Li2021, Kovachki2023} are the usual
candidates. In all cases, the trained network is meant to serve as a Reduced-Order Model (ROM), i.e., a fast surrogate
of a detailed model or of the measured system, in the same role as Foster and Cauer networks \cite{Lutz2018}, modal
truncation \cite{Antoulas2005}, or spatial thermal ROMs \cite{konigseder2026thermos}.

However, a physical system differs from a text in one important aspect: its behavior is fully described by a few
equations with a few parameters, which hold beyond the measured data. Humans have already condensed the underlying
physics, e.g., the motion of phonons and electrons in heat conduction, into a compact mathematical representation. In
language processing, in contrast, the data are fed in terms of their smallest atoms, i.e., letters, phonemes, or
words, and the network learns the structure from this foundation. For a physical system, the network sees only the
data and not the condensed law. It must learn what a thermal engineer knows a priori: that the temperature depends on
the whole history of the losses with an exponentially fading memory (heat capacity), that heat flows only to the
neighbors within one time step (conduction), and that this law is the same everywhere (homogeneity). Whether a network
can represent these properties depends on choices that are often made by habit. First, the input window decides how
much of the past a feedforward network sees. Second, the type of memory decides whether the model is a Finite Impulse
Response (FIR) or an Infinite Impulse Response (IIR) filter. Third, the spatial structure decides whether the network
learns a local law or a separate map for every position. Fourth, models that are rolled out in time integrate their
own errors. These pitfalls are well known in system identification \cite{Ljung1999} but rarely related to deep
learning architectures.

In this work, the thermal behavior of power semiconductor chips on a liquid-cooled copper heat spreader is learned by
the common deep learning architectures and checked against an exact reference. The focus is not on the best model but
on what each model can represent, what it actually learns, and how many parameters it needs. The contribution of this
article is threefold. First, MLPs, temporal and spatial CNNs, LSTMs, convolutional LSTMs, Transformers, and FNOs are
interpreted in terms of the physics they can represent, and ablation studies on the input window, the memory, and the
spatial coupling quantify these interpretations. Second, the trained networks are analyzed by probing, pruning, and a
comparison with the minimum model size, which shows that every weight learns something, but that the networks use
about three orders of magnitude more parameters than the physics requires. Third, the results are a counterexample to
the common belief that a sufficiently large network learns any physics from data: the universal approximation theorem
\cite{Hornik1989} guarantees that a representation exists, but not that it is found, how large it is, or that it holds
beyond the data.

The article is structured as follows: Section~II introduces the physical system, Section~III the network topologies
and the physics they represent, and Section~IV the simulation setup. Section~V presents the results and ablations of
each topology, Section~VI discusses what physics is learned, where, how, and where networks should be used, and
Section~VII concludes the article.

\section{Physical System}
\subsection{Semiconductor Chips on a Cooled Heat Spreader}
\begin{figure}[t]
\centering
\resizebox{0.85\columnwidth}{!}{%
\begin{tikzpicture}[font=\scriptsize, x={(1cm,0cm)}, y={(0.5cm,0.38cm)}, z={(0cm,1cm)}]
\fill[cBlue!12] (-0.15,-0.15,-0.40) -- (3.65,-0.15,-0.40) -- (3.65,-0.15,-0.06) -- (-0.15,-0.15,-0.06) -- cycle;
\fill[cBlue!20] (3.65,-0.15,-0.40) -- (3.65,2.65,-0.40) -- (3.65,2.65,-0.06) -- (3.65,-0.15,-0.06) -- cycle;
\draw[cBlue] (-0.15,-0.15,-0.40) -- (3.65,-0.15,-0.40) -- (3.65,2.65,-0.40) -- (3.65,2.65,-0.06) --
  (3.65,-0.15,-0.06) -- (-0.15,-0.15,-0.06) -- cycle (3.65,-0.15,-0.40) -- (3.65,-0.15,-0.06);
\fill[gray!25] (0,0,0) -- (3.5,0,0) -- (3.5,0,0.2) -- (0,0,0.2) -- cycle;
\fill[gray!40] (3.5,0,0) -- (3.5,2.5,0) -- (3.5,2.5,0.2) -- (3.5,0,0.2) -- cycle;
\fill[gray!10] (0,0,0.2) -- (3.5,0,0.2) -- (3.5,2.5,0.2) -- (0,2.5,0.2) -- cycle;
\draw[black] (0,0,0) -- (3.5,0,0) -- (3.5,2.5,0) -- (3.5,2.5,0.2) -- (0,2.5,0.2) -- (0,0,0.2) -- cycle
  (0,0,0.2) -- (3.5,0,0.2) -- (3.5,2.5,0.2) (3.5,0,0) -- (3.5,0,0.2);
\foreach \x/\y/\w/\l in {0.6/0.4/0.7/0.6, 2.1/1.4/0.7/0.7}
  \fill[cRed!75] (\x,\y,0.2) -- (\x+\w,\y,0.2) -- (\x+\w,\y+\l,0.2) -- (\x,\y+\l,0.2) -- cycle;
\node[text=cRed, anchor=west] at (3.65,2.5,0.35) {chips, $P(t)$};
\draw[cRed, thick, dashed] (0,1.25,0.2) -- (3.5,1.25,0.2);
\node[anchor=east] at (-0.05,0,0.1) {Cu, thickness $d$};
\node[text=cBlue, anchor=north] at (1.75,-0.15,-0.42) {cold plate, $h$, $T_\mathrm a$};
\begin{scope}[x={(1cm,0cm)}, y={(0cm,1cm)}, shift={(-1.75,-1.65)}]
  \node[mfblk=black, minimum width=1.3cm] (d3) at (0,0) {3D\\$\theta(x,y,z,t)$};
  \node[mfblk=cGreen, minimum width=1.3cm] (d2) at (2.3,0) {2D\\$\theta(x,y,t)$};
  \node[mfblk=cPurple, minimum width=1.3cm] (d1) at (4.6,0) {1D\\$\theta(x,t)$};
  \node[mfblk=cBlue, minimum width=1.3cm] (d0) at (6.9,0) {0D\\$\bar\theta(t)$};
  \draw[mfarr] (d3) -- node[above, font=\tiny] {$\mathrm{Bi}_d{\ll}1$} (d2);
  \draw[mfarr] (d2) -- node[above, font=\tiny] {unif.\ in $y$} (d1);
  \draw[mfarr] (d1) -- node[above, font=\tiny] {mean} (d0);
\end{scope}
\end{tikzpicture}}
\caption{Physical system: semiconductor chips (red) on a copper heat spreader on a liquid-cooled cold plate (blue),
and its exact reduction from 3D to 0D (bottom). The 2D plate follows from the small Biot number $\mathrm{Bi}_d$
across the thickness, the 1D line (dashed red) from losses that do not depend on $y$, and the 0D mean, a single RC
element, from the area average. Colors of the boxes: topologies trained on each level.}
\label{fig:system}
\end{figure}
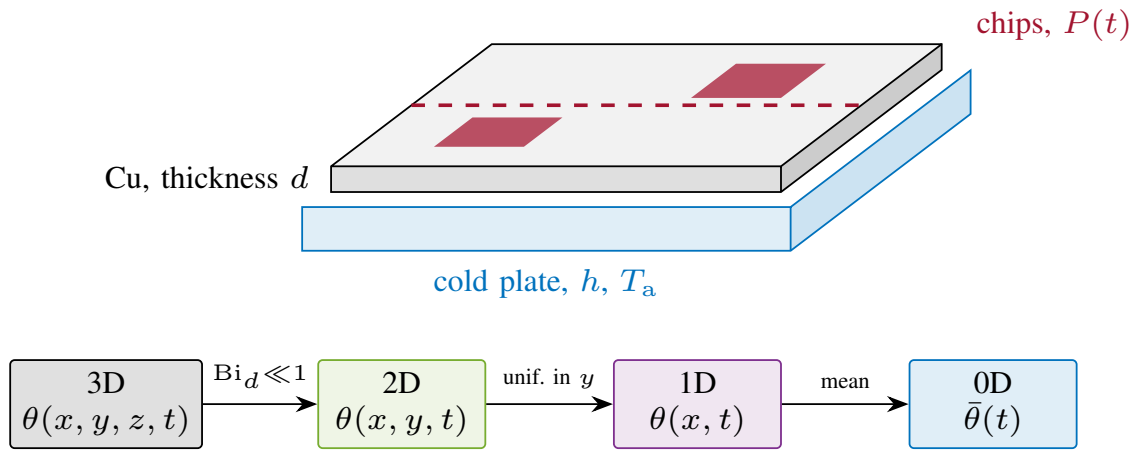

As shown in Fig.~\ref{fig:system}, semiconductor chips (e.g., IGBT or MOSFET dies) are mounted on a thin copper heat
spreader of thickness $d$, cooled from below by a liquid cold plate with the lumped heat transfer coefficient $h$; all
other faces are adiabatic. The chip losses $P(t)$ are the heat source, and the temperature rise $\theta = T - T_\mathrm
a$ above the coolant temperature $T_\mathrm a$ is to be learned. The heat conduction reads \cite{Bergman2011}:
\begin{equation}
  \rho c\,\frac{\partial\theta}{\partial t} = \nabla\cdot(k\nabla\theta) + \dot q,
  \qquad -k\,\frac{\partial\theta}{\partial n} = h\,\theta \ \text{on } \Gamma_h,
  \label{eq:heat}
\end{equation}
where $\rho c$ is the volumetric heat capacity, $k$ the thermal conductivity, $\dot q$ the loss density, and
$\partial/\partial n$ the derivative normal to the cooled face $\Gamma_h$. With prescribed losses, \eqref{eq:heat} is
linear in $\theta$; the coupling from the temperature back to the losses is excluded.

\subsection{Reduction from 3D to 0D}
If the Biot number across the thickness, $\mathrm{Bi}_d = hd/k$, is small and the diffusion time $d^2/\kappa$ with
$\kappa = k/(\rho c)$ is shorter than the time step, the temperature can be averaged over $d$, and the cooling becomes a
sink term of the 2D plate:
\begin{equation}
  \dot\theta = \kappa\,\nabla_{xy}^2\theta - \frac{\theta}{\tau_\mathrm c} + \frac{q''}{\rho c\,d},
  \qquad \tau_\mathrm c = \frac{\rho c\,d}{h},
  \label{eq:plate}
\end{equation}
where $q''$ is the areal loss density and $\tau_\mathrm c$ the cooling time constant. For losses uniform in $y$,
\eqref{eq:plate} reduces exactly to the 1D line $\theta(x,t)$. Averaging over the area $A$ removes the Laplacian,
because no heat leaves through the adiabatic edges, and the mean rise obeys exactly one RC element:
\begin{equation}
  \tau_\mathrm c\,\dot{\bar\theta} + \bar\theta = R_\mathrm{th}P, \qquad R_\mathrm{th} = \frac{1}{hA},
  \label{eq:rc}
\end{equation}
for any distribution of the total loss $P$. This hierarchy is itself a chain of physics-based ROMs without a fitted
parameter, as spatial thermal ROMs provide for less regular geometries \cite{konigseder2026thermos}; the networks are
asked to learn the same reduced models from data.

\subsection{Model Discretization}
With the time step $\Delta t$ and losses constant within one sample (zero-order hold), the solution of \eqref{eq:rc} is
exact \cite{Franklin1998}:
\begin{equation}
  \theta_{n+1} = a\,\theta_n + (1-a)\,R_\mathrm{th}P_n, \qquad a = e^{-\Delta t/\tau_\mathrm c}.
  \label{eq:zoh}
\end{equation}
Three properties decide what a network must learn. First, \eqref{eq:zoh} is a first-order IIR filter, i.e., a
convolution of the losses with an exponentially decaying impulse response $h_k$:
\begin{equation}
  \theta_n = \sum_{k=1}^{n} \underbrace{(1-a)\,a^{k-1}R_\mathrm{th}}_{h_k}\,P_{n-k},
  \qquad \sum_{k \ge W}\frac{h_k}{R_\mathrm{th}} = a^{W-1}.
  \label{eq:fir}
\end{equation}
An FIR filter of length $W$ thus loses the share $a^{W-1}$ of the response, whatever it does inside the window.
Second, the system has only two parameters, $a$ and $R_\mathrm{th}$. Third, the exact one-step operator of the field
with the cell size $\Delta x$ reads
\begin{equation}
  \vect\theta_{n+1} = \vect\Phi\vect\theta_n + \vect\Psi\vect s_n, \qquad
  \vect\Phi = e^{\mathrm{Fo}\,\vect L - \beta\vect I},
  \label{eq:field}
\end{equation}
where $\vect L$ is the finite-volume Laplacian with zero-flux edges, $\mathrm{Fo} = \kappa\Delta t/\Delta x^2$ the
Fourier number, $\beta = \Delta t/\tau_\mathrm c$ the cooling per step, and $\vect s_n$ the heating per step and cell.
Away from the edges, every row of $\vect\Phi$ is the same, rapidly decaying kernel, i.e., $\vect\Phi$ is a convolution
with the moments $\sum_k\Phi_k = e^{-\beta}$ (cooling) and $\sum_k k^2\Phi_k = 2\,\mathrm{Fo}\,e^{-\beta}$ (diffusion).

\textbf{Remark 1:} A model rolled out in time feeds back its predictions. With a one-step error $\vect\varepsilon$,
the rollout error obeys $\vect e_{n+1} = \vect\Phi\vect e_n + \vect\varepsilon$ and grows towards
$\|\vect\varepsilon\|/(1 - e^{-\beta})$: a slowly cooled system integrates its own prediction errors, which makes
one-step accuracy a poor indicator of rollout accuracy.

\section{Neural Network Topologies}
Six topologies are evaluated, each with a different inductive bias. Table~\ref{tab:models} summarizes which of the a
priori properties of Section~II (memory, conduction, homogeneity, boundary conditions) each can represent.

\begin{table}[t]
\centering
\caption{Topologies and the physical properties they represent.}
\label{tab:models}
\footnotesize\setlength{\tabcolsep}{3pt}
\begin{tabular}{@{}llll@{}}
\toprule
Topology & Filter type & Memory & Space \\
\midrule
MLP (window) & dense non-linear FIR & $W$ samples & -- \\
TCN (dilated) & hierarchical FIR & $R_\mathrm f$ samples & -- \\
CNN stepper & learned stencil & one step, fed back & local, shared \\
LSTM & non-linear IIR & unbounded & -- \\
ConvLSTM & stencil + IIR & unbounded, per cell & local, shared \\
Transformer & attention FIR & window/positions & -- \\
FNO & spectral filter & one step & global \\
\bottomrule
\end{tabular}
\end{table}

\subsection{Feedforward Network (MLP)}
\begin{figure}[t]
\centering
\resizebox{0.85\columnwidth}{!}{%
\begin{tikzpicture}[font=\scriptsize, >={Stealth[length=1.3mm]}]
\tikzset{inp/.style={circle, draw=black, fill=white, minimum size=3.6mm, inner sep=0pt},
         neu/.style={circle, draw=cOrange, fill=cOrange!15, minimum size=3.6mm, inner sep=0pt},
         dly/.style={rectangle, draw=gray, fill=gray!10, minimum width=5mm, minimum height=3.5mm, inner sep=0.5pt,
                     font=\tiny},
         con/.style={draw=gray!55, line width=0.25pt}}
\node (P) at (0,1.55) {$P_n$};
\node[dly] (z1) at (0,0.95) {$z^{-1}$};
\node[dly] (z2) at (0,0.25) {$z^{-1}$};
\node at (0,-0.35) {$\vdots$};
\node[dly] (z3) at (0,-0.95) {$z^{-1}$};
\draw[->] (P) -- (z1); \draw[->] (z1) -- (z2);
\foreach \j/\y in {1/0.95, 2/0.25, 3/-0.45, 4/-0.95} \node[inp] (x\j) at (1.0,\y) {};
\foreach \j/\y in {1/1.2, 2/0.5, 3/-0.2, 4/-0.9} {\node[neu] (a\j) at (2.0,\y) {}; \node[neu] (b\j) at (2.9,\y) {};}
\node[neu, fill=cOrange] (o) at (3.8,0.15) {};
\foreach \i in {1,...,4} \foreach \j in {1,...,4} {\draw[con] (x\i) -- (a\j); \draw[con] (a\i) -- (b\j);}
\foreach \i in {1,...,4} \draw[con] (b\i) -- (o);
\foreach \i in {1,...,4} \node[inp] at (x\i) {};
\foreach \i in {1,...,4} {\node[neu] at (a\i) {}; \node[neu] at (b\i) {};}
\node[neu, fill=cOrange] at (o) {};
\draw[->] (z1) -- (x1); \draw[->] (z2) -- (x2); \draw[->] (z3) -- (x4);
\draw[->] (o) -- (4.35,0.15) node[right] {$\hat\theta_n$};
\node[anchor=north] at (0.5,-1.15) {window $W$};
\node[anchor=north, text=cOrange] at (2.75,-1.15) {$\phi(\vect W_l\vect a_{l-1} + \vect b_l)$};
\begin{scope}[shift={(5.3,-0.95)}]
  \draw[->] (0,0) -- (3.0,0) node[below left, font=\tiny] {lag $k$};
  \draw[->] (0,0) -- (0,2.3) node[left, font=\tiny] {$h_k$};
  \foreach \k in {1,...,18} {
    \pgfmathsetmacro{\hh}{2.0*0.87^(\k-1)}
    \ifnum\k<9 \fill[cOrange] (0.15*\k-0.05,0) rectangle ++(0.1,\hh);
    \else \fill[gray!35] (0.15*\k-0.05,0) rectangle ++(0.1,\hh); \fi}
  \draw[cRed, dashed] (1.28,0) -- (1.28,2.2) node[above, font=\tiny] {$W$};
  \node[font=\tiny, text=cOrange, align=center] at (0.65,2.4) {seen};
  \node[font=\tiny, text=gray, align=center] at (2.3,1.2) {lost:\\$a^{W-1}$};
\end{scope}
\end{tikzpicture}}
\caption{MLP on a window of the losses. Left: a tapped delay line ($z^{-1}$: one-sample delay) forms the input window,
followed by fully connected layers. Right: impulse response $h_k$ of the RC element; only the part inside the window
(orange) can be represented, the tail (gray) is lost for any network size, i.e., the MLP is an FIR filter without
heat capacity.}
\label{fig:mlp}
\end{figure}
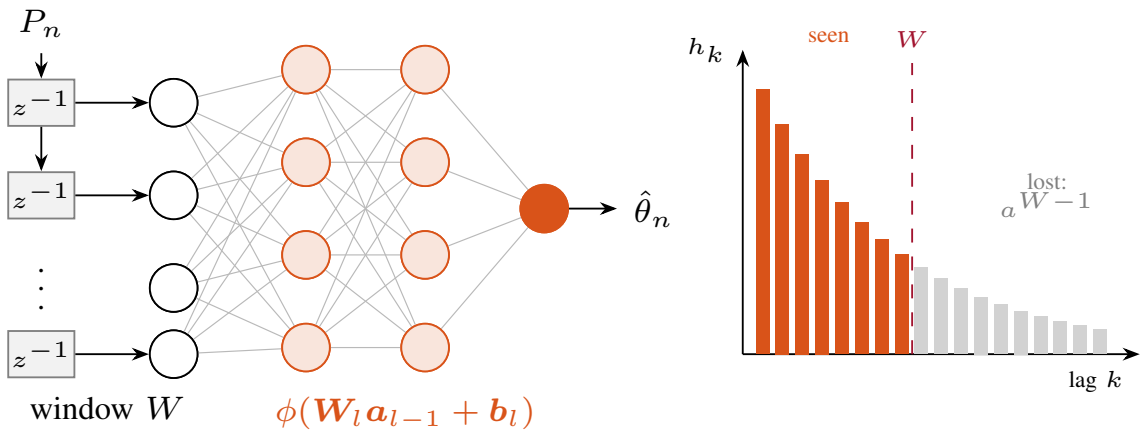

The MLP maps the window $\vect x_n = [P_{n-1}, \dots, P_{n-W}]^\top$ through $L$ layers to the temperature:
\begin{equation}
  \vect a_l = \phi\big(\vect W_l\vect a_{l-1} + \vect b_l\big), \quad \vect a_0 = \vect x_n, \qquad
  \hat\theta_n = \vect w_\mathrm o^\top\vect a_L + b_\mathrm o,
  \label{eq:mlp}
\end{equation}
where $\vect W_l$, $\vect b_l$ are the weights and biases of layer $l$, $\phi(\cdot)$ is the activation, and $\vect
w_\mathrm o$, $b_\mathrm o$ form the output. As shown in Fig.~\ref{fig:mlp}, the window is a tapped delay line, and the
MLP is a non-linear FIR filter without state, i.e., without heat capacity. By \eqref{eq:fir}, its error is bounded from
below by the truncated tail $a^{W-1}$ for any width and depth; the best linear filter on the same window is therefore
used as reference.

\subsection{Convolutional Networks (TCN and CNN)}
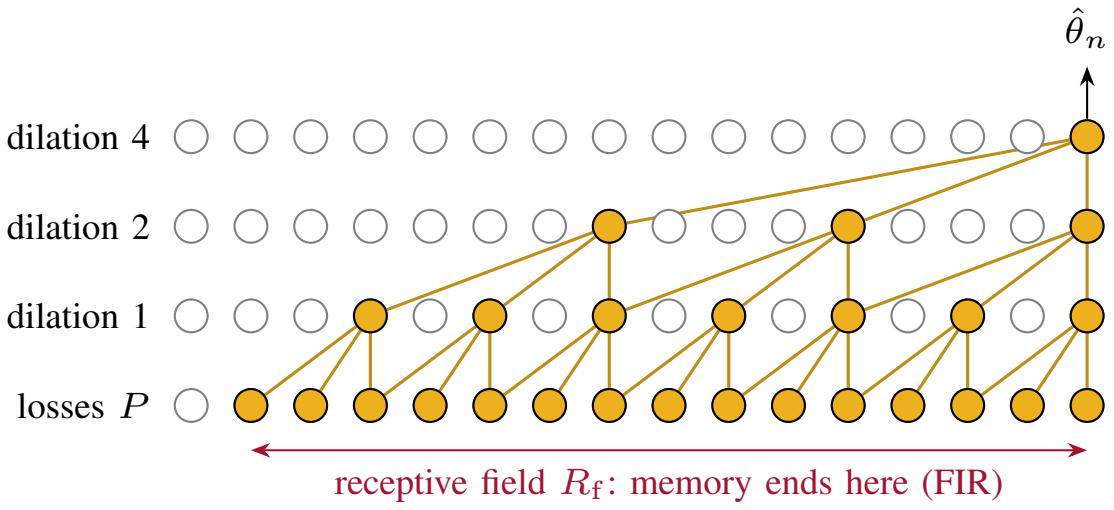
\begin{figure}[t]
\centering
\resizebox{0.85\columnwidth}{!}{%
\begin{tikzpicture}[font=\scriptsize, >={Stealth[length=1.3mm]}]
\def\s{0.4}
\tikzset{nd/.style={circle, draw=gray, fill=white, inner sep=0pt, minimum size=2.2mm},
         hn/.style={circle, draw=black, fill=cYellow, inner sep=0pt, minimum size=2.2mm},
         hl/.style={draw=cYellow!80!black, line width=0.6pt}}
\foreach \i in {15,11,7} \draw[hl] (\i*\s,1.2) -- (15*\s,1.8);
\foreach \i in {15,11,7} \foreach \k in {0,2,4} {\pgfmathtruncatemacro\j{\i-\k} \draw[hl] (\j*\s,0.6) -- (\i*\s,1.2);}
\foreach \i in {3,5,...,15} \foreach \k in {0,1,2} {\pgfmathtruncatemacro\j{\i-\k} \draw[hl] (\j*\s,0) -- (\i*\s,0.6);}
\foreach \y in {0,0.6,1.2,1.8} \foreach \i in {0,...,15} \node[nd] at (\i*\s,\y) {};
\foreach \i in {1,...,15} \node[hn] at (\i*\s,0) {};
\foreach \i in {3,5,...,15} \node[hn] at (\i*\s,0.6) {};
\foreach \i in {7,11,15} \node[hn] at (\i*\s,1.2) {};
\node[hn] at (15*\s,1.8) {};
\node[anchor=east] at (-0.15,0) {losses $P$};
\node[anchor=east] at (-0.15,0.6) {dilation 1};
\node[anchor=east] at (-0.15,1.2) {dilation 2};
\node[anchor=east] at (-0.15,1.8) {dilation 4};
\draw[->] (15*\s,1.92) -- ++(0,0.35) node[above] {$\hat\theta_n$};
\draw[<->, cRed] (1*\s,-0.3) -- node[below] {receptive field $R_\mathrm f$: memory ends here (FIR)} (15*\s,-0.3);
\end{tikzpicture}}
\caption{Causal dilated convolutions of the TCN, drawn for $L = 3$ layers with $K = 3$ taps. Filled: the samples and
intermediate values that reach the newest output; every node of a layer uses the same kernel (weight sharing). The
memory doubles with every layer but ends at the receptive field $R_\mathrm f$.}
\label{fig:tcn}
\end{figure}

A convolution shares one small kernel over all positions, in time or in space. Along time, the causal Temporal
Convolutional Network (TCN) stacks $L$ convolutions with $K$ taps and the dilations $1, 2, \dots, 2^{L-1}$
\cite{Waibel1989, Yu2016}, which gives the receptive field $R_\mathrm f = 1 + (K-1)(2^L-1)$ (Fig.~\ref{fig:tcn}). It is
a hierarchical FIR filter that reaches further back than the MLP at lower cost, but still loses the share
$a^{R_\mathrm f-1}$ of the response.

\begin{figure}[t]
\centering
\resizebox{0.85\columnwidth}{!}{%
\begin{tikzpicture}[font=\scriptsize, >={Stealth[length=1.3mm]}]
\def\d{0.3}
\tikzset{cell/.style={rectangle, draw=black!60, minimum size=\d cm, inner sep=0pt, line width=0.3pt},
         ghost/.style={rectangle, draw=gray, dashed, minimum size=\d cm, inner sep=0pt},
         win/.style={rectangle, draw=cRed, line width=0.9pt, rounded corners=1pt, inner sep=0pt}}
\def\thv{{10,15,25,45,70,85,70,45,30,25,35,55}}
\def\sv{{0,0,5,40,80,40,5,0,0,10,40,10}}
\foreach \i in {0,...,11} {
  \pgfmathsetmacro{\a}{\thv[\i]} \node[cell, fill=cBlue!\a] at (\i*\d, 0) {};
  \pgfmathsetmacro{\b}{\sv[\i]} \node[cell, fill=cRed!\b] at (\i*\d, -\d) {};}
\foreach \x in {-1,-2,12,13} {\node[ghost] at (\x*\d, 0) {}; \node[ghost] at (\x*\d, -\d) {};}
\node[anchor=east] at (-3.0*\d, 0) {$\vect\theta_n$};
\node[anchor=east] at (-3.0*\d, -\d) {$\vect s_n$};
\node[text=gray, anchor=south, font=\tiny, align=center] at (-1.5*\d, 0.5*\d) {ghost:\\adiabatic};
\foreach \c/\y in {0/-1.25, 1/-1.55} \foreach \i in {0,...,11} {
  \pgfmathsetmacro{\v}{mod(37*\i + 53*\c, 50) + 5} \node[cell, fill=cGreen!\v] at (\i*\d, \y) {};}
\node[anchor=east, align=right] at (-0.7*\d, -1.4) {$C$ hidden\\channels};
\foreach \i in {0,...,11} {\pgfmathsetmacro{\o}{mod(29*\i, 40) + 10} \node[cell, fill=cGreen!\o] at (\i*\d, -2.5) {};}
\node[anchor=east] at (-0.7*\d, -2.5) {$\Delta\vect\theta$};
\node[win, minimum width=5*\d cm, minimum height=2*\d cm] (w1) at (3*\d, -0.5*\d) {};
\node[win, minimum width=5*\d cm, minimum height=2*\d cm] (w2) at (9*\d, -0.5*\d) {};
\draw[->, cRed] (w1.south) -- (3*\d, -1.25+0.5*\d);
\draw[->, cRed] (w2.south) -- (9*\d, -1.25+0.5*\d);
\node[text=cRed, anchor=south] at (6*\d, 0.55) {same kernel everywhere: homogeneous conduction};
\node[win, minimum width=5*\d cm, minimum height=2*\d cm] (w3) at (6*\d, -1.4) {};
\draw[->, cRed] (w3.south) -- (6*\d, -2.5+0.5*\d);
\node[circle, draw=black, fill=white, inner sep=0pt, minimum size=3.5mm] (pl) at (15.5*\d, -2.5) {$+$};
\draw[->] (11.5*\d, -2.5) -- (pl);
\draw[->] (13.5*\d, 0) -- (15.5*\d, 0) -- (pl);
\draw[->] (pl) -- ++(0.7,0) node[right] {$\vect\theta_{n+1}$};

\end{tikzpicture}}
\caption{CNN stepper (1D, 12 cells drawn). The temperature $\vect\theta_n$ and the heating $\vect s_n$ are convolved into
$C$ hidden channels and into the temperature change $\Delta\vect\theta$. Red: the kernel, i.e., a learned stencil that
is the same at every cell (local and homogeneous conduction). Dashed gray cells: mirrored ghost cells (adiabatic
edges). In the rollout, $\vect\theta_{n+1}$ is fed back as the next input.}
\label{fig:cnn}
\end{figure}
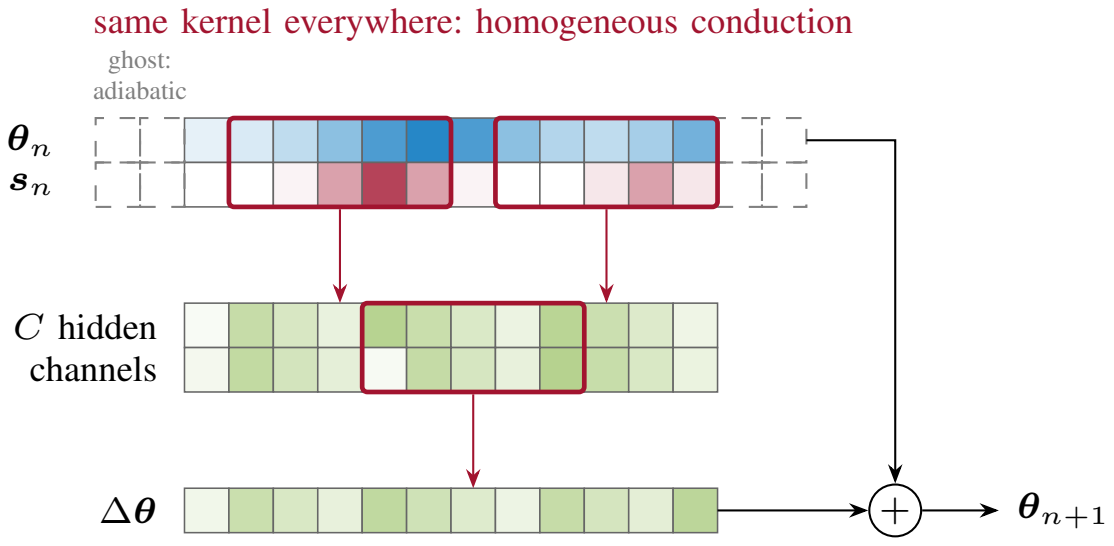

Along space, a convolution is a stencil. The CNN stepper of Fig.~\ref{fig:cnn} learns the residual update
\begin{equation}
  \vect\theta_{n+1} = \vect\theta_n + \Delta_\mathrm{ref}\,
  \mathrm{conv}_2\Big(\tanh\big(\mathrm{conv}_1([\vect\theta_n/\theta_\mathrm{ref};\ \vect s_n/s_\mathrm{ref}])\big)\Big),
  \label{eq:cnn}
\end{equation}
where $\mathrm{conv}_{1,2}$ are convolutions with $K$ taps ($K \times K$ in 2D) and $C$ hidden channels, and
$\theta_\mathrm{ref}$, $s_\mathrm{ref}$, $\Delta_\mathrm{ref}$ scale the signals to order one. Three properties of
\eqref{eq:plate} are built in. First, locality: heat travels only to the neighbors within one step. Second, weight
sharing expresses homogeneity, so the model is independent of the domain size. Third, mirrored ghost cells in the
padding represent the adiabatic edges. The kernel is the learned counterpart of a row of $\vect\Phi$ in
\eqref{eq:field}. The memory, however, is not part of the CNN: it receives $\vect\theta_n$ as input and is rolled out,
which exposes it to Remark~1. A dense MLP stepper without these properties serves as reference.

\subsection{Long Short-Term Memory (LSTM)}
\begin{figure}[t]
\centering
\resizebox{0.85\columnwidth}{!}{%
\begin{tikzpicture}[font=\scriptsize, >={Stealth[length=1.3mm]}, x=0.78cm, y=0.72cm]
\tikzset{gate/.style={rectangle, rounded corners=1pt, draw=cBlue, fill=cBlue, text=white, minimum width=5.5mm,
                      minimum height=4mm, inner sep=1pt},
         op/.style={circle, draw=black, fill=white, minimum size=3.6mm, inner sep=0pt},
         act/.style={ellipse, draw=cBlue, fill=cBlue!12, minimum width=7mm, minimum height=3.6mm, inner sep=0pt},
         sig/.style={->, black}, cec/.style={->, line width=1.4pt, cRed}}
\draw[rounded corners=3pt, draw=black!25, fill=black!3] (0,-0.1) rectangle (8,4.0);
\node[gate] (fg) at (1.5,1.0) {$\sigma$};
\node[gate] (ig) at (2.8,1.0) {$\sigma$};
\node[gate] (gg) at (3.9,1.0) {$\tanh$};
\node[gate] (og) at (5.4,1.0) {$\sigma$};
\node[op] (mf) at (1.5,3.3) {$\times$};
\node[op] (pl) at (3.9,3.3) {$+$};
\node[op] (mi) at (3.9,2.3) {$\times$};
\node[act] (tc) at (6.4,2.5) {$\tanh$};
\node[op] (mo) at (6.4,1.6) {$\times$};
\draw[cec] (-0.6,3.3) node[left, text=cRed] {$\vect c_{n-1}$} -- (mf);
\draw[cec] (mf) -- (pl);
\draw[cec] (pl) -- (8.6,3.3) node[right, text=cRed] {$\vect c_n$};
\node[text=cRed, anchor=south, font=\tiny] at (2.7,3.4) {cell state = stored heat};
\draw (-0.6,0.25) node[left] {$\vect h_{n-1}$} -- (5.4,0.25);
\draw (0.6,-0.7) node[below] {$P_n$} -- (0.6,0.25);
\fill (0.6,0.25) circle (1.3pt);
\foreach \g in {fg, ig, gg, og} {\draw[sig] (\g |- 0,0.25) -- (\g); \fill (\g |- 0,0.25) circle (1pt);}
\draw[sig] (fg) -- node[left] {$\vect f_n$} (mf);
\node[font=\tiny, text=cRed, anchor=east] at (1.3,2.75) {decay $\approx a$};
\draw[sig] (ig) |- node[pos=0.25, left] {$\vect i_n$} (mi);
\draw[sig] (gg) -- node[right] {$\vect g_n$} (mi);
\draw[sig] (mi) -- (pl);
\node[font=\tiny, text=cRed, anchor=west] at (4.0,2.8) {injected heat};
\draw[sig] (og) |- node[pos=0.25, left] {$\vect o_n$} (mo);
\draw[sig] (6.4,3.3) -- (tc);
\fill (6.4,3.3) circle (1.3pt);
\draw[sig] (tc) -- (mo);
\draw (mo) -- (7.4,1.6);
\fill (7.4,1.6) circle (1.3pt);
\draw[sig] (7.4,1.6) |- (8.6,0.25) node[right] {$\vect h_n$};
\draw[sig] (7.4,1.6) -- (7.4,4.5) node[above] {$\hat\theta_n = \vect w_\mathrm o^\top\vect h_n + b_\mathrm o$};
\end{tikzpicture}}
\caption{LSTM cell \cite{Hochreiter1997, Gers2000}. Blue boxes: layers with weights acting on $[\vect h_{n-1}; P_n]$;
circles: element-wise operations. Thick red line: the cell state, which is only scaled by the forget gate and added
to; it plays the role of the stored heat, the forget gate that of the decay $a$ per sample, and $\vect i_n \odot \vect g_n$
that of the injected heat (IIR filter).}
\label{fig:lstm}
\end{figure}
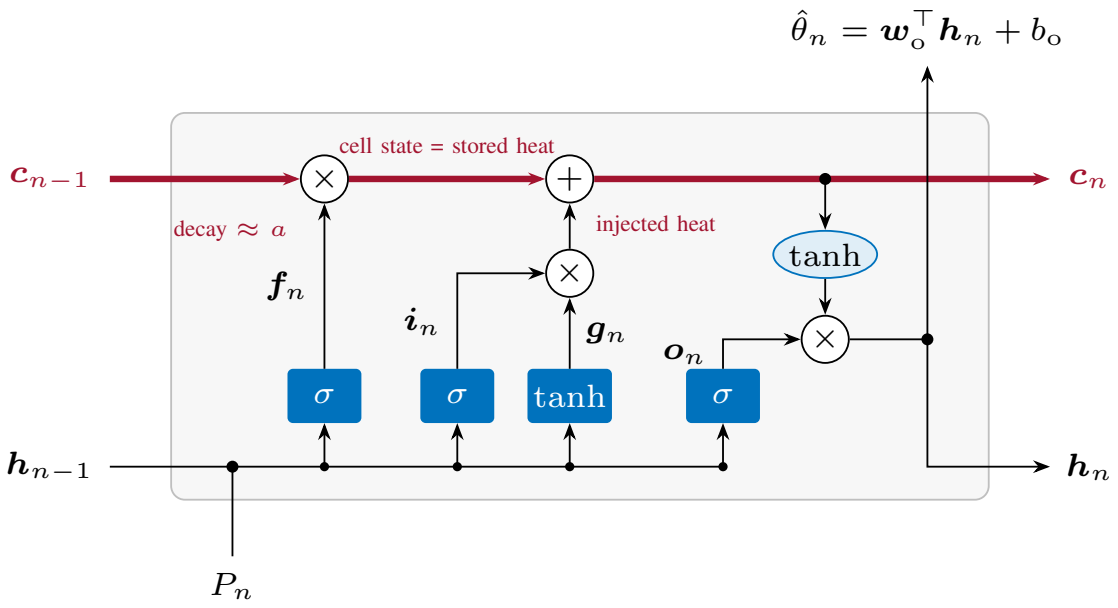

The LSTM \cite{Hochreiter1997, Gers2000} of Fig.~\ref{fig:lstm} carries a cell state that is updated additively:
\begin{equation}
  \vect c_n = \vect f_n \odot \vect c_{n-1} + \vect i_n \odot \vect g_n, \qquad
  \vect h_n = \vect o_n \odot \tanh(\vect c_n),
  \label{eq:lstm}
\end{equation}
where $\vect f_n$, $\vect i_n$, $\vect o_n$ are the forget, input, and output gates (sigmoids $\sigma$ of a linear map of
$[\vect h_{n-1}; P_n]$), $\vect g_n$ is the candidate, and $\odot$ the element-wise product. Comparing \eqref{eq:lstm}
with \eqref{eq:zoh} shows the physical meaning: the cell state is the stored heat, a forget gate $f = a$ is the
thermal decay per sample, and $\vect i_n \odot \vect g_n$ is the injected heat $(1-a)R_\mathrm{th}P_n$. The LSTM is thus
a non-linear IIR filter that contains the RC element exactly, but has to learn the time constant as its forget gate.
The additive update also passes the gradient back in time without a weight matrix, which avoids the vanishing
gradients of plain recurrent networks \cite{Bengio1994, Pascanu2013}.

\subsection{Convolutional LSTM (ConvLSTM)}
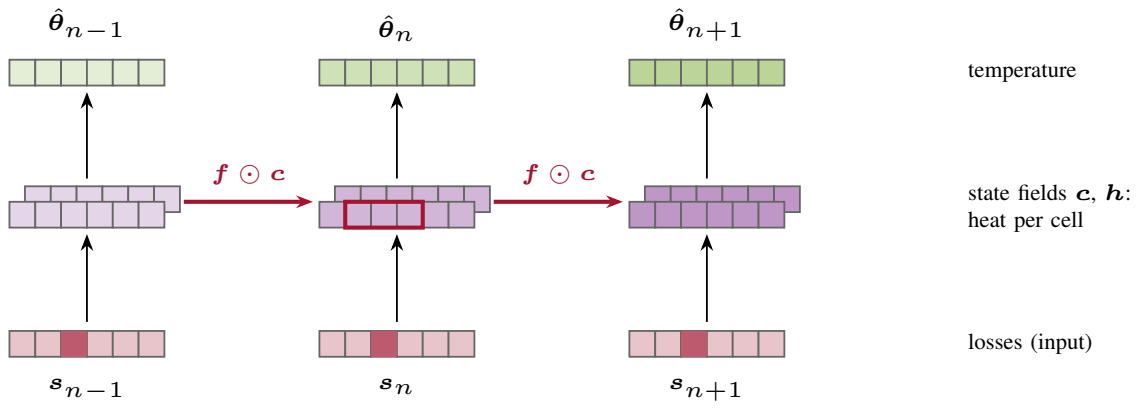
\begin{figure}[t]
\centering
\resizebox{0.85\columnwidth}{!}{%
\begin{tikzpicture}[font=\scriptsize, >={Stealth[length=1.3mm]}]
\def\w{0.2}
\newcommand{\strip}[3]{\foreach \i in {0,...,5} \draw[black!60, fill=#3] (#1+\i*\w,#2) rectangle ++(\w,\w);}
\foreach \t/\x/\v in {{n-1}/0/20, n/2.4/35, {n+1}/4.8/50} {
  \strip{\x}{0}{cRed!25}
  \fill[cRed!70] (\x+2*\w,0) rectangle ++(\w,\w);
  \strip{\x+0.12}{1.12}{cPurple!\v}
  \strip{\x}{1.0}{cPurple!\v!white}
  \strip{\x}{2.1}{cGreen!\v}
  \draw[->] (\x+0.6,0.27) -- (\x+0.6,0.95);
  \draw[->] (\x+0.6,1.38) -- (\x+0.6,2.05);
  \node[below, font=\tiny] at (\x+0.6,-0.05) {$\vect s_{\t}$};
  \node[above, font=\tiny] at (\x+0.6,2.32) {$\hat{\vect\theta}_{\t}$};
}
\foreach \x in {0,2.4} \draw[->, cRed, line width=0.9pt] (\x+1.35,1.2) -- node[above, font=\tiny] {$\vect f\odot\vect c$}
  (\x+2.35,1.2);
\draw[cRed, line width=0.9pt] (2.4+2*\w-\w,1.0) rectangle ++(3*\w,\w);
\node[anchor=west, align=left, font=\tiny] at (7.3,0.1) {losses (input)};
\node[anchor=west, align=left, font=\tiny] at (7.3,1.15) {state fields $\vect c$, $\vect h$:\\heat per cell};
\node[anchor=west, align=left, font=\tiny] at (7.3,2.2) {temperature};
\end{tikzpicture}}
\caption{ConvLSTM unrolled over three steps (six cells drawn). The losses $\vect s_n$ (dark: a chip) are the only
input; the state is a stack of $H$ cell maps $\vect c$ (back) and hidden maps $\vect h$ (front) on the grid, carried from
step to step by the forget gate (red arrows, heat capacity and cooling). Red box: the neighborhood of $K$ cells (drawn: $K = 3$) that
reaches one cell of the next state (conduction); over $n$ steps it grows to $2n+1$ cells.}
\label{fig:clstm_arch}
\end{figure}

The ConvLSTM \cite{Shi2015} replaces every matrix product of the LSTM by a convolution, so that $\vect h_n$ and
$\vect c_n$ become fields with $H$ channels (Fig.~\ref{fig:clstm_arch}). It receives only the losses $\vect s_n$ and
must build up the temperature in its state. Linearized around a working point,
\begin{equation}
  \vect c_n \approx \bar{\vect f}\odot\vect c_{n-1} + \bar{\vect i}\odot\big(\vect W_{g,h} * \vect h_{n-1}
  + \vect W_{g,x} * \vect s_n + \vect b_g\big),
  \label{eq:clstm}
\end{equation}
where $*$ is the convolution, $\bar{\vect f}$, $\bar{\vect i}$ are the gates at the working point, and $\vect W_{g,h}$,
$\vect W_{g,x}$, $\vect b_g$ the kernels and bias of the candidate. Equation~\eqref{eq:clstm} contains the three terms of
\eqref{eq:field}: the decay $e^{-\beta}$, the stencil $\mathrm{Fo}\,\vect L$, and the source. The ConvLSTM is therefore
the only topology that represents memory, local and homogeneous conduction, and the boundary condition at once. Two
ablations remove one ingredient each: a kernel of size one (LSTM per cell, no conduction) and a CNN $\vect s_n \to
\vect\theta_n$ (no memory).

\subsection{Transformer}
The Transformer \cite{Vaswani2017} replaces the recurrence by attention. The output for token (time step) $n$ is a
weighted sum over the values $\vect v_j$ of earlier tokens:
\begin{equation}
  \vect z_n = \sum_{j \le n} \alpha_{n,j}\,\vect v_j, \qquad
  \alpha_{n,j} = \mathrm{softmax}_j\!\left(\frac{\vect q_n^\top\vect k_j}{\sqrt{d_k}} + b_{n-j}\right),
  \label{eq:att}
\end{equation}
where $\vect q_n$, $\vect k_j$, $\vect v_j$ are linear maps (query, key, value) of dimension $d_k$, and $b_{n-j}$ is an
optional learned bias per lag. Physically, \eqref{eq:att} is an FIR filter with a data-dependent kernel. Attention is
invariant to the order of the tokens; time enters only through the positional encoding. The common sinusoidal
encoding of absolute positions is compared with a relative bias $b_{n-j}$ restricted to a window, which mirrors the
time invariance of \eqref{eq:fir}. Neither variant has a state.

\subsection{Fourier Neural Operator (FNO)}
A neural operator learns a map between functions rather than between vectors of one grid \cite{Kovachki2023}. The FNO
\cite{Li2021} multiplies the lowest spectral modes of the field by learned weights per mode and adds a local path and an
activation. For the spreader, this matches the physics: with adiabatic edges, the steady state of a line of length
$\ell$, $-kd\,\theta'' + h\,\theta = q''$, is diagonal in the cosine modes $\cos(m\pi x/\ell)$,
\begin{equation}
  \theta_m = G_m\,q''_m, \qquad G_m = \frac{1}{h + kd\,(m\pi/\ell)^2},
  \label{eq:fno}
\end{equation}
where $\theta_m$, $q''_m$ are the mode amplitudes. One weight per mode is the exact operator, a low-pass filter set by
the spreading length $\sqrt{kd/h}$, and since the weights belong to wavelengths, the FNO can be evaluated on other
grids. Its kernel is global, however, which is not needed for one short time step, whose operator $\vect\Phi$ is local.

\section{Simulation Setup}
\subsection{Physical Parameters and Data}
Table~\ref{tab:phys} lists the parameters of the reference system. The small Biot number and the short diffusion time
across $d$ validate the 2D reduction. The time step is $\tau_\mathrm c/20$, i.e., $a = 0.951$, so that a window of
$W = 20$, 40, and 80 samples loses 39\,\%, 14\,\%, and 2\,\% of the impulse response. The exact field kernel holds
99.7\,\% of its weight within five cells, and the rollout amplification of Remark~1 is $1/(1-e^{-\beta}) \approx 21$.

\begin{table}[t]
\centering
\caption{Physical parameters (copper at 300\,K \cite{Bergman2011}) and derived quantities.}
\label{tab:phys}
\footnotesize\setlength{\tabcolsep}{2.5pt}
\begin{tabular}{@{}llr@{}}
\toprule
Quantity & Symbol & Value \\
\midrule
Conductivity, heat capacity & $k$, $\rho c$ & 401\,W/mK, 3.44\,MJ/m$^3$K \\
Thickness, heat transfer coeff. & $d$, $h$ & 1\,mm, 5000\,W/m$^2$K \\
Cell size, time step & $\Delta x$, $\Delta t$ & 4\,mm, 34.4\,ms \\
\midrule
Biot number, diffusion time & $\mathrm{Bi}_d$, $d^2/\kappa$ & 0.012, 8.6\,ms \\
Time constant, decay per step & $\tau_\mathrm c$, $a$ & 0.69\,s (20 steps), 0.951 \\
Fourier number, cooling per step & $\mathrm{Fo}$, $\beta$ & 0.25, 0.05 \\
Spreading length, max.\ heating & $\sqrt{kd/h}$, $s_\mathrm{max}$ & 9.0\,mm, 0.05\,K \\
\bottomrule
\end{tabular}
\end{table}

All data are virtual measurements from the exact zero-order-hold solution \eqref{eq:zoh}, for the fields mode by mode
in the eigenbasis of $\vect L$; they contain no discretization error and no noise. The spreader starts at the coolant
temperature ($\vect\theta_0 = \vect 0$), all edges are adiabatic (mirrored ghost cells), and no losses occur before
$t = 0$ (zero padding). The losses are random and piecewise constant: in 0D, levels of 0--1\,W ($R_\mathrm{th} = 1$\,K/W)
held for 5--29 samples; in 1D and 2D, Gaussian hot spots of 6--20\,mm width or rectangular chips of 8--24\,mm, switching
every 10--40 steps. The Transformer predicts the temperature of one 16\,$\times$\,16\,mm chip on the $32 \times 32$
plate, a Foster network with time constants over more than one decade, and is compared with an LSTM on the same task.
The FNO is trained on steady line profiles and, for the mission, on the one-step map of the CNN stepper. In
Section~VI, the losses are generated by a current $|i| \le 1$\,A with $P = R\,i^2$ and $R = 1\,\Omega$.

\subsection{Network Parameters, Training, and Data Splitting}
Table~\ref{tab:setup} lists the topology, size, training, and test data of every network. All networks are trained with
Adam \cite{Kingma2015} on the mean squared error with a cosine decay of the learning rate \cite{Loshchilov2017}; the
recurrent networks use Backpropagation Through Time (BPTT) \cite{Werbos1990} with gradient clipping
\cite{Pascanu2013} and a forget bias of one \cite{Gers2000}. The CNN steppers use $\theta_\mathrm{ref} = 5$\,K (1D) or
1\,K (2D), $s_\mathrm{ref} = s_\mathrm{max}$, and $\Delta_\mathrm{ref} = 0.1$\,K. All networks are implemented from scratch
in NumPy, with gradients verified against finite differences. The data are split by generation: in 0D, every
iteration draws fresh sequences, and the test sequences are twice as long; the CNN steppers are trained on all one-step
pairs of fixed trajectories (12\,800 in 1D, 4800 in 2D; 400 in a small-data ablation) and tested by a free rollout; the
ConvLSTMs draw sequences from a pool. All spatial models are also tested on unseen domain sizes.

\begin{table*}[t]
\centering
\caption{Network topologies, sizes, training, and test data. Train data: trajectories $\times$ steps (fresh: new random
sequences in every iteration; pool: drawn from fixed trajectories); It.: iterations; $B$: batch size; $\eta$: initial
learning rate; Test: sequences $\times$ steps, free rollout from $\vect\theta_0 = \vect 0$; Transfer: unseen domain,
input range, or sequence length $2T$ (twice the training length).}
\label{tab:setup}
\footnotesize\setlength{\tabcolsep}{2.3pt}
\begin{tabular}{@{}lllllrlrrlll@{}}
\toprule
Topology & Level (cells) & Input $\to$ output & Topology & $\phi$ & Weights & Train data & It. & $B$ & $\eta$ & Test & Transfer \\
\midrule
MLP & 0D & $P_{n-1:n-W}{\to}\theta_n$ & $W = 40$, $[32, 32]$ & tanh & 2401 & fresh $100$ & 1500 & 32 & $10^{-2}$ & $8 \times 200$ & -- \\
TCN & 0D & $P_{1:n}{\to}\theta_n$ & $L{=}5$, $K{=}3$, $C{=}8$, $R_\mathrm f{=}63$ & tanh & 841 & fresh $100$ & 1500 & 32 & $10^{-2}$ & $8 \times 200$ & -- \\
LSTM & 0D & $P_{1:n}{\to}\theta_n$ & $H = 16$ & $\sigma$/tanh & 1169 & fresh $100$ & 1500 & 32 & $10^{-2}$ & $8 \times 200$ & -- \\
\midrule
CNN stepper & 1D, 64 & $\vect\theta_n,\vect s_n{\to}\vect\theta_{n+1}$ & $2 \to 8 \to 1$, $K = 5$ & tanh & 129 & $64 \times 200$ & 3000 & 32 & $3\cdot10^{-3}$ & $8 \times 300$ & 128 cells \\
MLP stepper & 1D, 64 & $\vect\theta_n,\vect s_n{\to}\vect\theta_{n+1}$ & $128 \to 128 \to 64$ & tanh & 24\,768 & $64 \times 200$ & 3000 & 32 & $3\cdot10^{-3}$ & $8 \times 300$ & -- \\
ConvLSTM & 1D, 64 & $\vect s_{1:n}{\to}\vect\theta_n$ & $H = 8$, $K = 3$ & $\sigma$/tanh & 905 & pool 128, $80$ & 1000 & 8 & $10^{-2}$ & $8 \times 160$ & 128 cells \\
\quad LSTM per cell & 1D, 64 & $\vect s_{1:n}{\to}\vect\theta_n$ & $H = 8$, $K = 1$ & $\sigma$/tanh & 329 & pool 128, $80$ & 1000 & 8 & $10^{-2}$ & $8 \times 160$ & -- \\
\quad CNN w/o memory & 1D, 64 & $\vect s_n{\to}\vect\theta_n$ & $1 \to 8 \to 1$, $K = 5$ & tanh & 89 & pool 128, $80$ & 1000 & 8 & $10^{-2}$ & $8 \times 160$ & -- \\
\midrule
CNN stepper & 2D, $32^2$ & $\vect\theta_n,\vect s_n{\to}\vect\theta_{n+1}$ & $2 \to 8 \to 1$, $5 \times 5$ & tanh & 609 & $32 \times 150$ & 3000 & 16 & $3\cdot10^{-3}$ & $4 \times 200$ & $32 \times 64$ \\
MLP stepper & 2D, $32^2$ & $\vect\theta_n,\vect s_n{\to}\vect\theta_{n+1}$ & $2048 \to 128 \to 1024$ & tanh & 394\,368 & $32 \times 150$ & 3000 & 16 & $3\cdot10^{-3}$ & $4 \times 200$ & -- \\
ConvLSTM & 2D, $24^2$ & $\vect s_{1:n}{\to}\vect\theta_n$ & $H = 8$, $3 \times 3$ & $\sigma$/tanh & 2633 & pool 64, $60$ & 600 & 4 & $10^{-2}$ & $4 \times 120$ & $48 \times 48$ \\
\midrule
Transformer & chip, $32^2$ & $P_{1:n}{\to}\theta_n$ & $d{=}16$, 2 heads, sin. & ReLU & 2225 & fresh $100$ & 2000 & 16 & $3\cdot10^{-3}$ & $8 \times 200$ & $2T$ \\
Transformer & chip, $32^2$ & $P_{1:n}{\to}\theta_n$ & rel.\ bias, window 50 & ReLU & 2325 & fresh $100$ & 2000 & 16 & $3\cdot10^{-3}$ & $8 \times 200$ & $2T$ \\
LSTM & chip, $32^2$ & $P_{1:n}{\to}\theta_n$ & $H = 16$ & $\sigma$/tanh & 1169 & fresh $100$ & 2000 & 16 & $3\cdot10^{-3}$ & $8 \times 200$ & $2T$ \\
FNO & 1D, 64 & $q''{\to}\theta$ & $w{=}16$, 16 modes & ReLU & 8801 & 1000 prof. & 3000 & 32 & $3\cdot10^{-3}$ & 200 prof. & 32--256 \\
FNO stepper & 1D, 64 & $\vect\theta_n,\vect s_n{\to}\vect\theta_{n+1}$ & $w{=}16$, 16 modes & ReLU & 8817 & $64 \times 200$ & 3000 & 32 & $3\cdot10^{-3}$ & mission & -- \\
\midrule
MLP (VI) & 0D, current & $i_{n-1:n-W}{\to}\theta_n$ & $W = 80$, $4 \times 32$ & SiLU & 5793 & fresh $100$ & 1500 & 32 & $10^{-2}$ & $64 \times 200$ & $|i| \le 2$\,A \\
\bottomrule
\end{tabular}
\end{table*}

\subsection{Common Mission Profile and Error Metrics}
\begin{figure}[t]
\centering
\includegraphics[width=0.85\columnwidth]{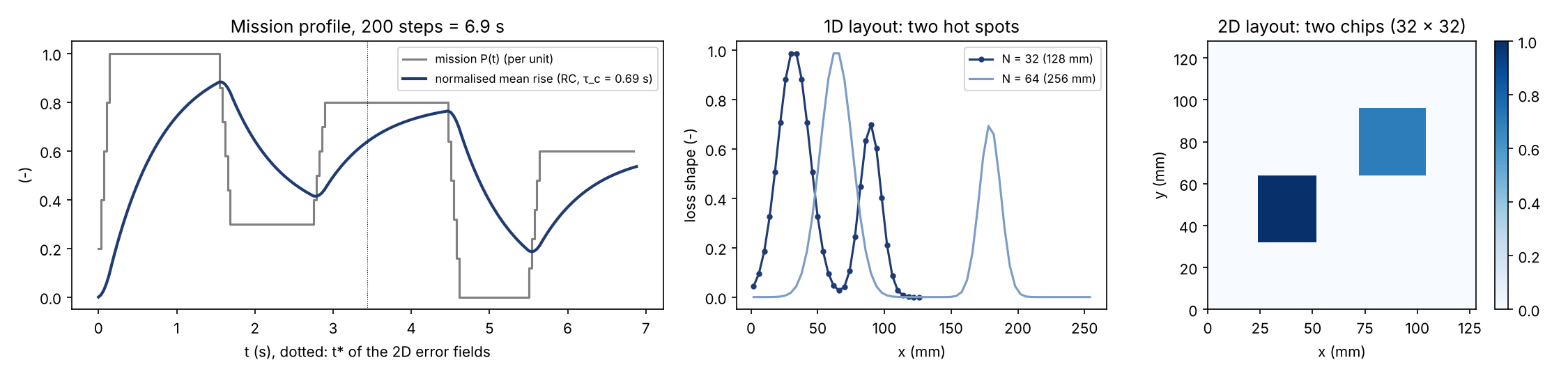}
\caption{Common mission profile. Left: losses $P(t)$ and exact normalized mean rise $y(t)$. Middle and right: loss
distribution of the 1D line (two hot spots) and the 2D plate (two chips).}
\label{fig:mission}
\end{figure}

All models are also evaluated on one mission profile (Fig.~\ref{fig:mission}) of 200 steps ($10\,\tau_\mathrm c$) with
the load levels 1.0, 0.3, 0.8, 0.0, and 0.6 per unit (full load, part load, idle, restart), distributed over two hot
spots (1D) or two chips (2D). Since the area mean of every view obeys \eqref{eq:rc} exactly, all models report the
normalized mean rise $y = \bar\theta/\bar\theta_\mathrm{ss}$ ($\bar\theta_\mathrm{ss}$: steady mean rise at full load),
whose RMSE $e_\mathrm{0D}$ is comparable between all models. The spatial models also report the field RMSE in mK (peak
rises 0.68\,K in 1D, 0.47\,K and 0.39\,K on the $32^2$ and $24^2$ plates).

\section{Simulation Results}
\subsection{Feedforward Network (MLP)}
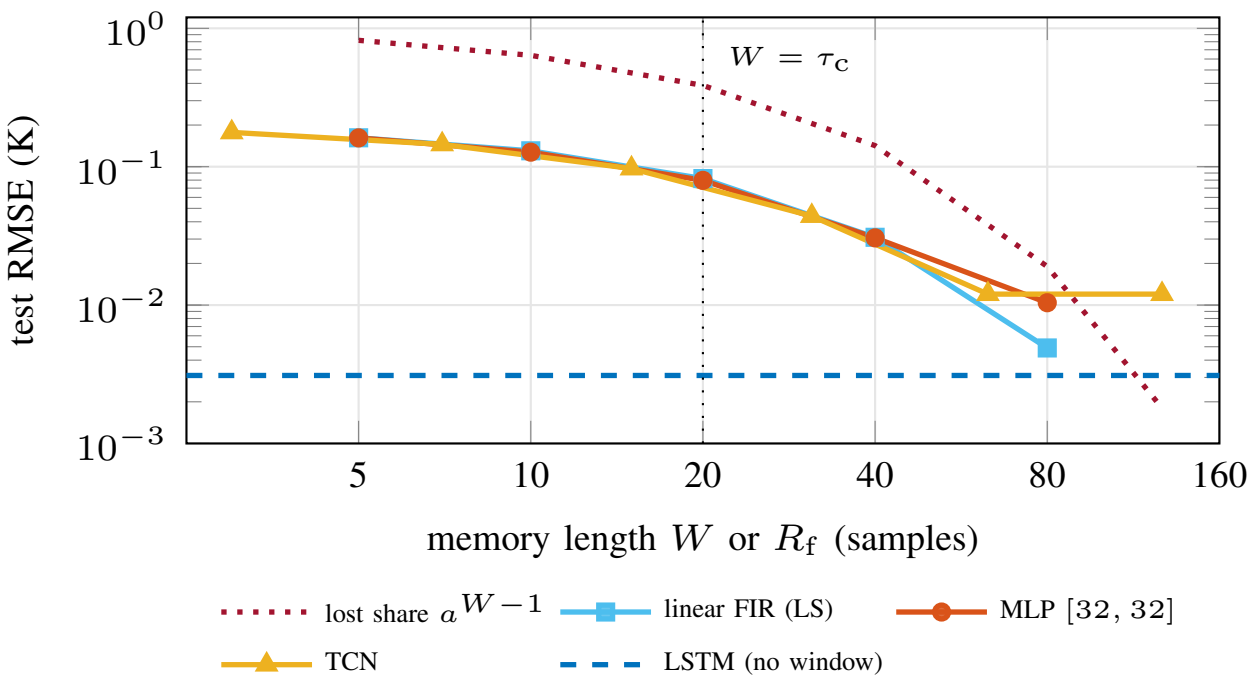
\begin{figure}[t]
\centering
\begin{tikzpicture}
\begin{axis}[mfaxis, width=0.95\columnwidth, height=4.4cm, xmode=log, ymode=log, xmin=2.5, xmax=160, ymin=1e-3,
  ymax=1.2, xlabel={memory length $W$ or $R_\mathrm f$ (samples)}, ylabel={test RMSE (K)},
  xtick={5,10,20,40,80,160}, xticklabels={5,10,20,40,80,160}, legend columns=3,
  every axis plot post/.style={}, legend style={at={(0.5,-0.3)}, anchor=north}]
\addplot[cRed, dotted, line width=1pt] coordinates {(5,0.819) (10,0.638) (20,0.387) (40,0.142) (80,0.019) (127,0.0018)};
\addlegendentry{lost share $a^{W-1}$}
\addplot[cCyan, line width=1pt, mark=square*, mark size=1.3pt] coordinates {(5,0.1618) (10,0.1303) (20,0.0821) (40,0.0309) (80,0.0049)};
\addlegendentry{linear FIR (LS)}
\addplot[cOrange, line width=1pt, mark=*, mark size=1.3pt] coordinates {(5,0.1615) (10,0.1274) (20,0.0797) (40,0.0306) (80,0.0104)};
\addlegendentry{MLP $[32, 32]$}
\addplot[cYellow, line width=1pt, mark=triangle*, mark size=1.6pt] coordinates {(3,0.177) (7,0.145) (15,0.097) (31,0.044) (63,0.012) (127,0.012)};
\addlegendentry{TCN}
\addplot[cBlue, line width=1pt, dashed] coordinates {(2.5,0.0031) (160,0.0031)};
\addlegendentry{LSTM (no window)}
\draw[black, dotted] (axis cs:20,1e-3) -- (axis cs:20,1.2);
\node[font=\tiny, anchor=north west] at (axis cs:20.5,1.0) {$W = \tau_\mathrm c$};
\end{axis}
\end{tikzpicture}
\caption{Ablation of the memory length (0D): test RMSE over the window $W$ (MLP, linear least-squares (LS) FIR
filter) or the receptive field $R_\mathrm f$ (TCN, $L = 1, \dots, 6$). Dotted red: lost share $a^{W-1}$ \eqref{eq:fir}, the
largest truncation error in K.}
\label{fig:window}
\end{figure}

The MLP with $W = 40 = 2\,\tau_\mathrm c$ stalls after about 250 iterations and reaches 0.030\,K test RMSE; its error is
set by the window, not by the fit. As shown in Fig.~\ref{fig:window}, the error follows the truncation bound $a^{W-1}$
and reaches, but does not beat, the best linear filter of the same window up to $W = 40$ (0.031\,K both); at $W = 80$ it
stays behind it (0.010 vs.\ 0.005\,K), because 80 inputs are harder to fit. A window of one time constant loses 39\,\% of
the response (0.080\,K). The limit is the information in the window, not the capacity. On the mission
($e_\mathrm{0D} = 0.035$), the MLP underestimates the rise in the cooling phases by up to 9\,\%, because its window cuts
off the tail of the step response. For a power module with time constants from milliseconds (chip) to minutes (heat
sink), such a window becomes impractically long, which is the practical argument for an IIR structure.

\subsection{Convolutional Networks (TCN and CNN)}
\textbf{Temporal.} The TCN with $R_\mathrm f = 63 = 3.2\,\tau_\mathrm c$ reaches 0.0116\,K, 2.6 times better than the MLP
with a third of its weights. Its error levels off at $R_\mathrm f = 63$ (Fig.~\ref{fig:window}): doubling the receptive
field reduces the lost share from 4.5\,\% to 0.2\,\% but not the error, i.e., the fit then limits it. Its impulse response
follows $h_k$ on average, scatters around it, and is zero beyond $R_\mathrm f$. On the mission, it reaches $e_\mathrm{0D}
= 0.014$ with a small bias in the long cooling phases.

\textbf{Spatial.} With all data, the CNN stepper and the dense MLP stepper reach a similar one-step error in 1D
($3.8\cdot10^{-4}$ vs.\ $5.6\cdot10^{-4}$\,K), but over a rollout of 300 steps the CNN reaches 0.015\,K and the MLP
0.029\,K with 192 times more weights. On the 2D plate, the CNN is 8 times more accurate in one step and 19 times in the
rollout (0.0015 vs.\ 0.028\,K) with 650 times fewer weights, which agrees with Remark~1. The learned kernel recovers the
physics: its single weights differ from the exact row of $\vect\Phi$ by up to 0.03, but its moments agree to four
digits, $\sum_k w_k = 0.95123$ ($e^{-\beta} = 0.95123$) and $\sum_k k^2 w_k = 0.4755$ ($2\,\mathrm{Fo}\,e^{-\beta} =
0.4756$). The data determine the cooling and the diffusion coefficient, while the smooth hot spots do not excite the
short wavelengths that would fix the single weights; with the sharp chip edges in 2D, also these are close (center 0.400
vs.\ 0.396).

Three ablations show the value and the limits of the convolution. First, with only 2 instead of 64 trajectories, the
CNN keeps its one-step accuracy, whereas that of the MLP degrades tenfold, because weight sharing makes every cell a
sample. Second, both steppers then drift to 0.74--0.82\,K in the rollout, because the small data set reaches only
0.98\,K while the test fields reach 1.31\,K; similarly, with $\theta_\mathrm{ref} = 1$\,K instead of 5\,K, the 1D rollout
became unstable (3.5\,K). Third, the CNN is a law and not a map of one domain: it transfers to 128 cells (5.3\,mK) and to
a $32 \times 64$ plate (1.0\,mK), where the MLP cannot even be evaluated. On the mission, the CNN reaches 2.9\,mK (1D)
and 1.2\,mK (2D), against 29.5 and 70.5\,mK for the MLP stepper, whose error is unstructured noise over the plate.

\subsection{Long Short-Term Memory (LSTM)}
The LSTM reaches 0.0035\,K on test sequences of twice the training length (maximum error about 2\,\% of the peak),
equal to its training error, so the learned memory extrapolates in time. It is 8 times more accurate than the MLP with
half of its parameters and 3.7 times more accurate than the TCN. The reason is the gradient path of the cell state:
after 100 steps back, the gradient of a plain recurrent network has decayed to $6\cdot10^{-31}$, whereas the LSTM keeps
$4\cdot10^{-3}$, about $0.95$ per step, i.e., the decay $a$ the cell has to represent. On the mission, it reaches
$e_\mathrm{0D} = 0.0031$, eleven times better than the MLP, without a window that cuts off the tails.

\subsection{Convolutional LSTM (ConvLSTM)}
\begin{figure*}[t]
\centering
\includegraphics[width=0.85\textwidth]{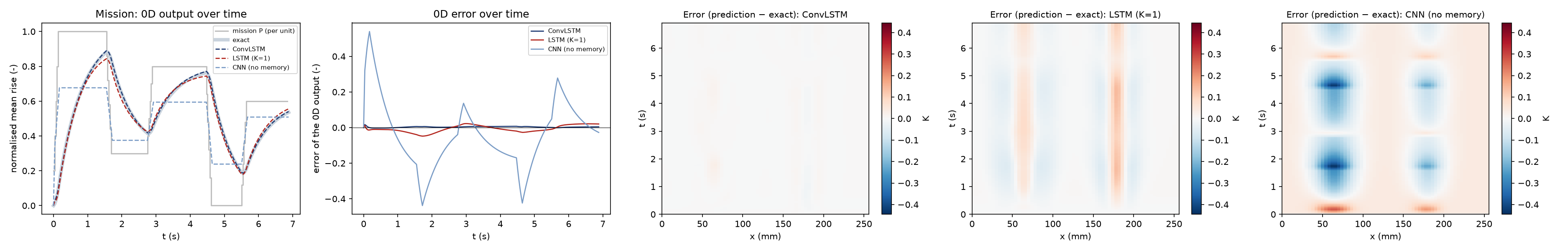}
\caption{Ablation of memory and conduction on the 1D line (mission). From left: normalized mean rise (exact: thick light
line) and its error; error maps $\hat\theta - \theta$ (K) over $x$ and $t$ of the ConvLSTM, the LSTM per cell ($K = 1$,
no conduction), and the CNN without memory, on a common scale.}
\label{fig:clstm}
\end{figure*}

From the losses alone, the ConvLSTM predicts the field with 0.0034\,K (1D, peak 0.90\,K) and 0.0022\,K (2D, peak
0.43\,K) without error growth beyond the training length, and it transfers to 128 cells and a $48 \times 48$ plate (1.8
and 1.2\,mK). One of its eight cell-state channels correlates with the temperature field with 0.997 (1D) and 0.971 (2D),
i.e., the state stores the heat as \eqref{eq:clstm} suggests. The ablations in Fig.~\ref{fig:clstm} remove one
ingredient each. The LSTM per cell reproduces the heating of each hot spot but not the spreading, so its error is sharp
at the hot spots and of opposite sign at the flanks (30.5\,mK on the mission). The CNN without memory has the correct
shape but the wrong level in every load phase (73.6\,mK). Only the combination reaches 3.3\,mK; in 2D, the values are
43.0, 31.7, and 3.4\,mK.

\subsection{Transformer}
With sinusoidal encoding, the Transformer learns the training length (0.0063\,K) but fails on twice the length
(0.109\,K), because later positions produce codes it has never seen. With the relative bias, its error is the same at
both lengths (0.0032 and 0.0031\,K). Its attention is interpretable: one head decays like the impulse response of the
chip, the other is nearly uniform, a moving mean for the slow modes. The LSTM, however, is three times more accurate
(0.0011\,K) with half of the parameters. On the mission, normalized with the steady chip rise, the sinusoidal variant
reaches $e_\mathrm{0D} = 0.285$, the relative-bias variant 0.012, and the LSTM 0.0036. The accuracy is decided by the
encoding of time, and in its best form the Transformer is a windowed FIR filter.

\subsection{Fourier Neural Operator (FNO)}
On the steady problem, the least-squares transfer function per mode matches $G_m$ of \eqref{eq:fno} to 0.2\,\% for the
first eight modes, and the FNO reaches 4.0\,mK on its training grid (peak 0.94\,K). On cells of 8, 2, and 1\,mm, it
keeps 4.8--5.8\,mK, whereas a CNN with seven taps, equally accurate on the training grid, is 10--17 times worse, because
its kernel spans cells and not a distance. For the transient mission, the picture reverses: the FNO stepper (8817
weights) reaches 3.2\,mK and $e_\mathrm{0D} = 0.0019$, a CNN stepper with the same inputs (353 weights) 1.2\,mK and
0.0015. One time step is a local operator, and the global Fourier layers bring no advantage.

\subsection{Comparison of the Topologies}
As shown in Table~\ref{tab:cmp}, $e_\mathrm{0D}$ spans more than two orders of magnitude, from 0.0017 to 0.26, although
all models learn the same linear physics, and the ranking follows the structure and not the size. In 0D, the IIR model
is 4.5 times more accurate than the TCN and 11 times more accurate than the MLP. On the plate, the CNN stepper with 650
times fewer parameters is 60 times more accurate in the field than the dense stepper. The stepper learns only one step
from the present field, whereas the ConvLSTM carries the whole history from the losses alone; it is thus the most
complete model, with field errors below 1\,\% of the peak. The Transformer and the FNO, transferred from other
domains, do not beat the classical topologies: their strengths, long contexts and grid independence, address problems
that this system does not pose.

\begin{table}[t]
\centering
\caption{All topologies on the common mission: $e_\mathrm{0D}$ and field RMSE (1D: over $x$ and $t$; 2D: over the
plate at $t = 3.44$\,s).}
\label{tab:cmp}
\footnotesize\setlength{\tabcolsep}{4pt}
\begin{tabular}{@{}llrrr@{}}
\toprule
Domain & Model & Weights & $e_\mathrm{0D}$ & Field (mK) \\
\midrule
0D & LSTM, $H = 16$ & 1169 & 0.0031 & -- \\
   & TCN, $R_\mathrm f = 63$ & 841 & 0.0139 & -- \\
   & MLP, $W = 40$ & 2401 & 0.0346 & -- \\
\midrule
1D & CNN stepper & 129 & 0.0017 & 2.9 \\
   & FNO stepper & 8817 & 0.0019 & 3.2 \\
   & ConvLSTM & 905 & 0.0044 & 3.3 \\
   & MLP stepper & 24\,768 & 0.0107 & 29.5 \\
   & LSTM per cell ($K = 1$) & 329 & 0.0203 & 30.5 \\
   & CNN without memory & 89 & 0.1926 & 73.6 \\
\midrule
2D & CNN stepper & 609 & 0.0059 & 1.2 \\
   & ConvLSTM & 2633 & 0.0109 & 3.4 \\
   & MLP stepper & 394\,368 & 0.1347 & 70.5 \\
   & LSTM per cell ($1 \times 1$) & 329 & 0.1765 & 43.0 \\
   & CNN without memory & 409 & 0.2556 & 31.7 \\
\midrule
Chip$^\ast$ & LSTM, $H = 16$ & 1169 & 0.0036 & -- \\
   & Transformer, relative bias & 2325 & 0.0121 & -- \\
   & Transformer, sinusoidal & 2225 & 0.2850 & -- \\
\bottomrule
\multicolumn{5}{@{}l}{\footnotesize $^\ast$ normalized with the steady chip rise (Foster network).}
\end{tabular}
\end{table}

\section{Discussion}
Section~V has shown that the topology decides what a network can represent. This section asks what physics is
learned (VI-A), where it is stored (VI-B), how it is learned (VI-C), and where networks should be used (VI-D). For this,
the RC element is driven by the current with $P = R\,i^2$, and the MLP in the last row of Table~\ref{tab:setup} is
used.

\subsection{What Physics Is Learned?}
The linear dynamics are learned where the topology encodes them: the kernel moments of the CNN, the decay of the LSTM
cell, the stored heat of the ConvLSTM, and the transfer function of the FNO. The Joule law, however, is not learned as a
law, and not independently of the activation. With a linear activation, the network predicts only the mean (0.188\,K,
$e_\mathrm{0D} = 0.34$); among the non-linear activations, SiLU \cite{Elfwing2018} reaches 0.012\,K, ReLU and tanh
0.021--0.022\,K, and sigmoid 0.025\,K, depending on how well they approximate an even function. Beyond the training
range, the behavior is entirely set by the activation: at $i = 2$\,A (exact 4.0\,K), the networks predict 1.3--1.4\,K
with sigmoid and tanh, which saturate, 2.4--2.6\,K with the ReLU family, which continues linearly, and 2.9\,K with SiLU.
None extrapolates the quadratic law; the networks learn the operating range rather than the law. The time axis shows
the same dependence: the Transformer learns the time invariance only if it is built in through the relative bias, and
the property that makes attention successful for language, flexible access to a long context, is irrelevant for a
fading memory, whereas the state that the system requires is missing. A topology learns the physics it shares with the
system, and nothing else.

\subsection{Where Is the Physics Learned?}
The trained $4 \times 32$ MLP (0.0103\,K) was analyzed with linear probes \cite{Alain2017}, layer rewinding
\cite{Zhang2022}, and Centered Kernel Alignment (CKA) \cite{Kornblith2019}. The physics sits in the first layer: the
temperature can be read from layer 1 with $R^2 = 0.990$ (0.583 before training), the input sensitivity follows the
impulse response (correlation 0.983), re-initializing layer 1 makes the network as bad as the mean (0.199\,K), and layer
1 is almost identical between seeds (CKA 0.945). The middle layers differ between seeds (CKA 0.76--0.79), i.e., they
implement the non-linearity in a different, interchangeable way in every run. The first layer thus learns the unique
physical filter, the other layers one of many parametrizations of $i^2$. Nevertheless, no layer is spare: re-initializing
any other layer increases the error five- to tenfold, so a simple law is distributed over all layers.

\subsection{How Is the Physics Learned?}
\begin{figure}[t]
\centering
\resizebox{0.9\columnwidth}{!}{%
\begin{tikzpicture}
\begin{groupplot}[group style={group size=2 by 1, horizontal sep=0.9cm, y descriptions at=edge left},
  mfaxis, width=0.545\columnwidth, height=4.6cm, ymode=log, ymin=7e-3, ymax=0.5, every axis plot post/.style={}]
\nextgroupplot[xlabel={sparsity (\%)}, ylabel={test RMSE (K)}, xmin=35, xmax=100,
  legend columns=2, legend style={at={(0.5,-0.32)}, anchor=north}]
\addplot[cRed, line width=1pt, mark=*, mark size=1.2pt] coordinates {(40,0.071) (64,0.176) (78.4,0.263) (87,0.300) (92.2,0.317) (95.3,0.324)};
\addlegendentry{no retraining}
\addplot[cOrange, line width=1pt, mark=square*, mark size=1.2pt] coordinates {(40,0.0118) (64,0.0209) (78.4,0.0328) (87,0.0627) (92.2,0.161) (95.3,0.188)};
\addlegendentry{fine-tuning}
\addplot[cBlue, line width=1pt, mark=*, mark size=1.2pt] coordinates {(40,0.0096) (64,0.0097) (78.4,0.0127) (87,0.0152) (92.2,0.0185) (95.3,0.0251)};
\addlegendentry{ticket}
\addplot[cPurple, line width=1pt, dashed, mark=triangle*, mark size=1.4pt] coordinates {(40,0.0092) (64,0.0103) (78.4,0.0137) (87,0.0190) (92.2,0.0258) (95.3,0.0339)};
\addlegendentry{random init.}
\addplot[black, dotted] coordinates {(35,0.0103) (100,0.0103)};
\addplot[black, dashed] coordinates {(35,0.186) (100,0.186)};
\mflabel{(a)}
\nextgroupplot[xlabel={remaining weights (-)}, xmode=log, xmin=200, xmax=8000,
  legend style={at={(0.5,-0.32)}, anchor=north}]
\addplot[cOrange, line width=1pt, mark=square*, mark size=1.2pt] coordinates {(4078,0.011) (2492,0.016) (1020,0.031) (340,0.099)};
\addlegendentry{pruned + fine-tuned}
\addplot[cGreen, line width=1pt, mark=*, mark size=1.2pt] coordinates {(4078,0.011) (2492,0.012) (1020,0.019) (340,0.066)};
\addlegendentry{from scratch}
\addplot[black, dotted] coordinates {(200,0.0103) (8000,0.0103)};
\addplot[black, dashed] coordinates {(200,0.186) (8000,0.186)};
\node[font=\tiny, anchor=south west] at (axis cs:210,0.0105) {dense};
\node[font=\tiny, anchor=north west] at (axis cs:210,0.18) {mean only};
\mflabel{(b)}
\end{groupplot}
\end{tikzpicture}}
\caption{Pruning of the current-driven $4 \times 32$ MLP (5664 weights without biases). (a) Unstructured magnitude
pruning: one-shot without retraining and with fine-tuning (mean of 3 seeds); iterative pruning with rewinding to the
initial weights (ticket) and the same masks with random weights (mean of 2 seeds). (b) Structured pruning of neurons
with fine-tuning versus the same architecture trained from scratch. Dotted: dense network; dashed: standard deviation
of $\theta$ (prediction of the mean).}
\label{fig:prun}
\end{figure}
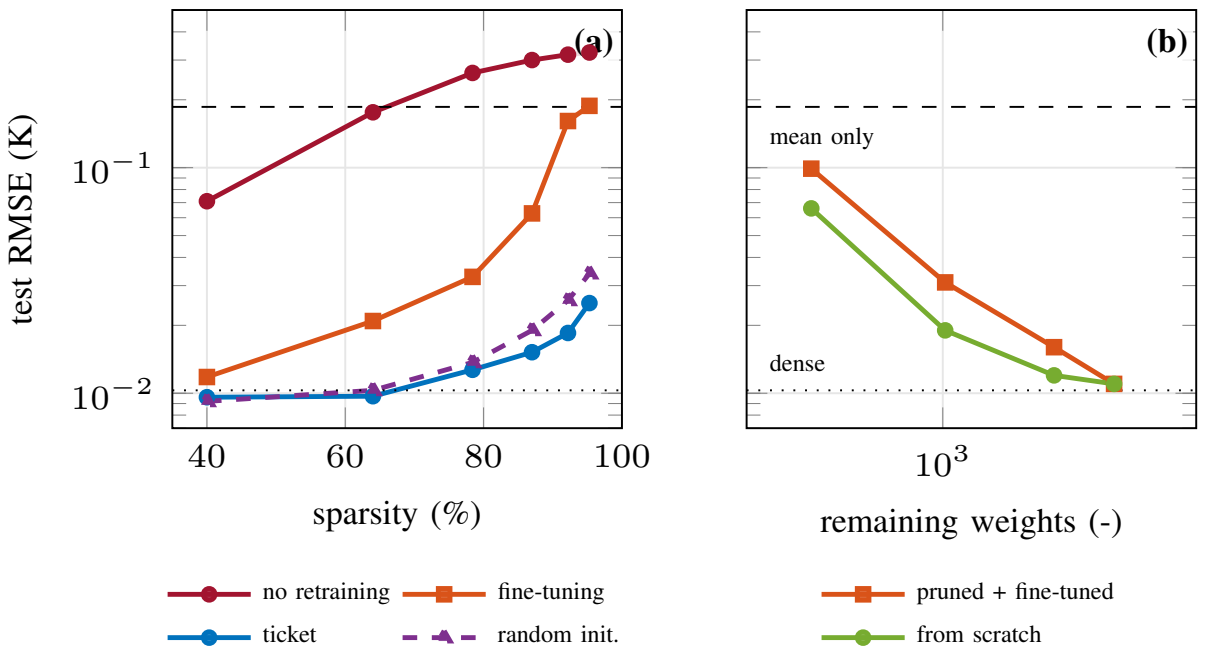

Pruning \cite{Han2015, Blalock2020} gives a surprising answer (Fig.~\ref{fig:prun}). Without retraining, almost nothing
can be removed: pruning 40\,\% of the smallest weights increases the error sevenfold, and from 78\,\% on the network is
worse than the mean, so every weight has learned something the others rely on. When the pruned network is retrained
from its initial weights (lottery ticket \cite{Frankle2019}), however, the dense error is kept up to 64\,\% sparsity, and
with 95\,\% removed (265 weights left) it still reaches 0.025\,K. The surviving input weights fall off with the lag like
the impulse response (correlation 0.80), and a small network trained from scratch is as good as or better than a pruned
one (0.019 vs.\ 0.031\,K with 18\,\% of the weights) \cite{Liu2019}. It is therefore unclear what the trained weights
represent: all are used, but their information can be re-learned by a network one twentieth of the size.

Table~\ref{tab:min} puts this into perspective: the RC recurrence reproduces the data with two parameters to machine
precision, a linear filter on $i^2$ needs 81, and the MLP several thousand without reaching the window limit. The
training choices confirm that the weights are not identifiable: the learning rate changes the error tenfold and
explains 86\,\% of the hyperparameter importance in Optuna \cite{Akiba2019}, Sharpness-Aware Minimization
\cite{Foret2021} finds a six times flatter minimum that is 23\,\% more accurate, and local losses \cite{Nokland2019}
cost 65\,\%. None of these choices would matter for the two-parameter model. The physics is learned by
over-parametrization, as one of many equivalent solutions, and not as the compact law.

\begin{table}[t]
\centering
\caption{Minimum size for the current-driven RC element: parameters $n_\mathrm p$ and test RMSE.}
\label{tab:min}
\footnotesize\setlength{\tabcolsep}{3pt}
\begin{tabular}{@{}llrr@{}}
\toprule
Model & Structure & $n_\mathrm p$ & RMSE (K) \\
\midrule
RC recurrence & $a\theta_n + b\,i_n^2$ & 2 & $4\cdot10^{-15}$ \\
Linear filter & $W = 80$ & 81 & 0.0034 \\
MLP $1 \times 8$, $1 \times 32$ & SiLU & 657, 2625 & 0.053, 0.015 \\
MLP $1 \times 57$ & SiLU, Optuna & 4675 & 0.0086 \\
MLP $2 \times 128$ & SiLU & 27\,009 & 0.0094 \\
MLP $4 \times 32$, 95\,\% pruned & SiLU, ticket & 265 & 0.0251 \\
\bottomrule
\end{tabular}
\end{table}

\subsection{Where Should Neural Networks Be Used?}
In practice, a trained network is a ROM. For the system of this study, physics-based ROMs already exist and are
superior: the exact reduction of Section~II, Foster and Cauer networks \cite{Lutz2018}, modal or balanced truncation
\cite{Antoulas2005}, and spatial thermal ROMs \cite{konigseder2026thermos} represent linear conduction with few,
interpretable parameters and hold beyond any training range. Replacing them by a network adds three orders of
magnitude of parameters and removes the ability to extrapolate. Neural networks are useful where such a model cannot be
derived or parametrized with reasonable effort, e.g., the thermal management system of an electric vehicle, whose
coolant and refrigerant loops couple pumps, valves, heat exchangers, battery, power electronics, and machine with
flow-dependent heat transfer, two-phase effects, and control, so that a first-principles model of the whole loop is too
slow or too uncertain. There, networks informed by the known physics improve the simulation considerably
\cite{bicer2026enhancing}. The present results suggest how: the known structure (memory, locality, conservation, the
Joule law) should be part of the topology or of the model around the network, which learns only what cannot be modeled.

\section{Conclusion}
The thermal behavior of semiconductor chips on a cooled heat spreader has been learned by six network topologies with
exact reference data from 3D to 0D. The error spans two orders of magnitude for the same physics and is set by whether
the topology matches the physics: the MLP loses the response outside its window for any size, the LSTM contains the RC
element in its cell state and is 11 times more accurate, and a CNN with 609 weights is 60 times more accurate in the
field than a dense network with 394\,368 weights.

The results are balanced. Networks learn physics where their structure allows it: the learned kernel matches cooling and
diffusion to four digits, the LSTM learns a fading memory that extrapolates in time, the ConvLSTM stores the temperature
in its state, and CNN and FNO transfer to unseen domains. They do not learn what is not built in: the Joule law only
within the training range and only as well as the activation allows, no extrapolation beyond the training loads, and
three orders of magnitude more parameters than the physics requires, of which every one carries information, although
95\,\% can be removed by retraining.

One may object that this is only one study. The point, however, is the simplicity of this one: a linear system,
simplified boundary conditions (one lumped heat transfer coefficient, adiabatic edges), no coupling from the temperature
to the losses, and exact, noise-free data. If networks already need the essential physics built in and fail to
extrapolate under these conditions, something is off in the expectation that they learn physics from data alone.
Compared with language, learning physics with neural networks is still far behind, even for these small examples.
Networks should therefore serve as ROMs where the physics is too complex to be modeled, such as the coolant loop of a
vehicle, built around the physics that is known, rather than replace physics-based ROMs where these exist.

The study is limited to one material, one geometry, and virtual measurements. Future research should consider, first,
topologies whose parameters are constrained to physical quantities, such as recurrent cells with physical time constants
or kernels with prescribed moments, and second, benchmarks that test beyond the training range by design, analogous to
the held-out tasks of language models.

\bibliographystyle{IEEEtran}
\bibliography{aiThermalPaper}

\end{document}